\documentclass[a4paper,twoside]{article}

\usepackage{epsfig}
\usepackage{subcaption}
\usepackage{calc}
\usepackage{amssymb}
\usepackage{amstext}
\usepackage{amsmath}
\usepackage{amsthm}
\usepackage{multicol}
\usepackage{pslatex}
\usepackage{apalike}
\usepackage{algorithm2e}
\usepackage[bottom]{footmisc}
\usepackage{graphicx}
\usepackage{booktabs}
\usepackage{array}
\usepackage{SCITEPRESS}%

\newcommand{\ers}{\mathrm{ERS}}

\begin{document}

\title{OARS-KV: Output-Aware Ranking with Query-Aware Static Allocation for Mixed-Precision KV Cache Quantization}

\author{\authorname{Yusuf Talha \c{C}etinkaya and Ayse Yilmazer-Metin}
\affiliation{Department of Computer Engineering, Istanbul Technical University, Istanbul, T\"urkiye}
\email{\{cetinkayay17, yilmazerayse\}@itu.edu.tr}
}


\abstract{Quantizing the key-value (KV) cache to 2 bits saves memory in large language models (LLMs) but costs accuracy. We propose OARS-KV (Output-Aware Ranking with Query-Aware Static Allocation), a mixed-precision method that keeps a few key channels at 4 bits and fixes them offline in one mask, so it requires no online scoring. OARS-KV ranks the channels within each layer with a new output-aware score, ERS, and takes the number of channels per layer from an existing query-aware score. Controlled experiments show that most of the gain comes from which channels are chosen. We build ERS from the part of the loss change that does not need the next tokens, because selections with similar local output error can move perplexity in opposite directions. We test OARS-KV at equal bits against published methods on three 1--1.7B model families, two corpora, and keys before and after rotary position embedding (RoPE). At 0.19 extra bits per key element, it recovers up to 72\% of the negative log-likelihood (NLL) increase of uniform 2-bit quantization. In the worst case, its perplexity is 1.1\% above the best compared method, against 2.2\% for the strongest competitor. On two 7--8B models, its worst-case gap is 0.3--0.7\%.}

\onecolumn \maketitle \normalsize \setcounter{footnote}{0} \vfill

\section{\uppercase{Introduction}}
\label{sec:introduction}
\noindent Large language models (LLMs) store the keys and values of all previous tokens in a key-value (KV)
cache. Its memory grows linearly with
context length and batch size \cite{vllm,kvsurvey}. Quantizing the
cache to 2 bits is a direct way to reduce this memory. KIVI \cite{kivi} showed that keys should be quantized per
channel and values per token. This recipe makes 2-bit caches practical, but a loss remains. On the models we
study, KIVI with uniform 2-bit keys and values, which we denote K2V2, raises perplexity by 10--29\% when keys are
quantized after the rotary position embedding (RoPE) \cite{roformer}. We call this increase the \emph{K2V2 loss}.

Mixed-precision methods recover part of this loss by keeping a small subset of key channels at 4 bits and
the rest at 2 bits \cite{mixkvq,kitty,chanmix}. These methods differ in two choices. The first is the
\emph{salience score}, a per-channel importance estimate that ranks the channels. The
second is the level at which the budget is shared, such as each head, each layer, or the whole model. The methods
are mostly compared with uniform 2-bit quantization, often at different average bit widths. It is therefore
unclear which choice produces the gain and how the methods compare at equal memory.

We addressed this question in controlled experiments at equal bits. Three findings shaped our method. First, the choice of channels is decisive. When every head upgrades the same number of channels, random channels
recover little of the K2V2 loss, and on Llama and Qwen 64--82\% of the gain of the best score comes from
\emph{which} channels it picks. Second, the local output error was not a reliable target for a selector. Two selections with similar output error
can change perplexity in opposite directions, because the change of the loss contains a signed term that depends on the actual
next tokens, which are unknown when the cache is quantized. We therefore designed an output-aware channel score, the
expected output-response score (ERS), that does not need the next tokens. Third, ERS ranks channels
best within a layer, but it misallocates the budget between layers. The query-weighted scale of MixKVQ
\cite{mixkvq} sets the per-layer budget better.

These findings lead to OARS-KV, a hybrid method that uses ERS to choose the channels within each layer and the query-weighted scale of MixKVQ to
set how many channels each layer receives (Figure~\ref{fig:method}). We make both decisions once, offline, so OARS-KV applies at inference one fixed mask. It therefore requires no online scoring or budget allocation and stores no per-block selection metadata.

We compare OARS-KV at equal bits with MixKVQ, Kitty
and an \emph{equal-memory baseline} on three model families, two corpora, keys quantized both before and after RoPE, and contexts of up to 4K tokens. No method is best at every point, but OARS-KV is never far from the best. In the worst case, its perplexity is
1.1\% above that of the best compared method, while the strongest competitor reaches 2.2\% (Table~\ref{tab:regret}).

The contributions of this paper are as follows.
\begin{itemize}
  \item We propose an output-aware channel score (ERS) for upgrading key channels from 2 to 4 bits. An oracle
        analysis shows that a label-dependent part of the loss, which output-error objectives cannot capture,
        separates good selections from bad ones.
  \item We separate the gain of mixed precision into two decisions, which channels to upgrade and how many
        channels each layer receives, and show that the two decisions need different scores and can both be
        fixed offline.
  \item We compare channel-wise mixed-precision methods at equal bits on a common quantizer, with paired tests
        corrected for multiple comparisons.
\end{itemize}

\section{\uppercase{Background}}
\label{sec:background}
\noindent 
\subsection{KV Cache Quantization with KIVI}
\label{sec:kivi}
\noindent KIVI \cite{kivi} quantizes
keys per channel and values per token, and stores each group with its own scale and offset (zero point). Keys need
per-channel treatment because a few key channels carry large outliers \cite{llmint8}. Each key vector of a head has $D$ \emph{channels}, and a channel is quantized across tokens. In our setting, a key group spans $G=32$ tokens of one channel, and the most recent block of up to $R=128$ tokens
stays in FP16 until it is complete. Values follow the same block rule as keys, whereas the official KIVI code keeps a sliding FP16 window for values. We apply this choice uniformly to all methods.

RoPE \cite{roformer} encodes the position of a token by rotating each pair of key channels by an angle that grows with the position. Keys can be cached after this rotation (post-RoPE), as in KIVI
and common serving stacks \cite{vllm}, or before it (pre-RoPE), as in KVQuant \cite{kvquant}. Pre-RoPE storage needs the same memory,
but the cached keys must be rotated whenever they are read. We report results for both.

In our measurements, 2-bit values alone raise perplexity by only 1.9--3.0\%, so most of the K2V2 loss comes from the
keys. Mixed
precision therefore upgrades $B$ of the $D$ key channels of a head to 4 bits. The upgraded channels keep the same grouping and need no extra scale or zero-point metadata. At the largest budget we test ($B/D=3/32$), this
costs $3/32\times 2\approx 0.19$ extra bits per key element.

\subsection{Channel-Wise Mixed Precision}
\noindent \textbf{MixKVQ.} MixKVQ \cite{mixkvq} introduced a salience score that uses the queries. For channel $d$ of KV head $h$ in
layer $l$ and a block $j$ of $R$ tokens, it multiplies the mean absolute query of the channel by the 2-bit
quantization step of its keys:
\begin{equation}
  a^{(j)}_{l,h,d}=\Bigl(\frac{1}{|\mathcal{G}_h|\,R}\sum_{g\in\mathcal{G}_h}\sum_{t\in j}|q_{g,t,d}|\Bigr)\cdot
  \frac{\bar{\rho}^{(j)}_{l,h,d}}{2^{2}-1}.
  \label{eq:qws}
\end{equation}
Here $\mathcal{G}_h$ is the set of query heads that share KV head $h$, and $\bar{\rho}^{(j)}_{l,h,d}$ is the key
range of the channel averaged over the groups of block $j$. We refer to $a$ as the query-weighted scale. It estimates the error in the attention logits that a 2-bit channel causes. MixKVQ recomputes the score for every
block and assigns precision tiers with model-wide thresholds that are tuned once per model. Its costs are online scoring at every block, which MixKVQ
reports at 2.17\% of the layer time, and per-block selection metadata.

\textbf{Kitty.} Kitty \cite{kitty} upgrades a fixed fraction of the channels in each head to 4 bits. Its
salience score is the mean absolute key, and it re-selects the channels for every block.

\textbf{ChanMix.} ChanMix \cite{chanmix} keeps selected heads at 4 bits and forms channel classes from the
dynamic range within each layer. We do not reimplement it, but we use its salience score, the key range, as a budget score (Section~\ref{sec:analysis}).

\textbf{Output-aware scores.} QAQ \cite{qaq}
propagates key errors through the softmax and the values to set per-token precision, and the concurrent AATC
\cite{aatc} derives an expected attention-output distortion through the softmax Jacobian, the values and the output
projection. We use this output-aware perspective to score the realized
error reduction from upgrading individual raw key channels from 2 to 4 bits.

\begin{figure*}[t]
  \centering
  \includegraphics[width=\textwidth]{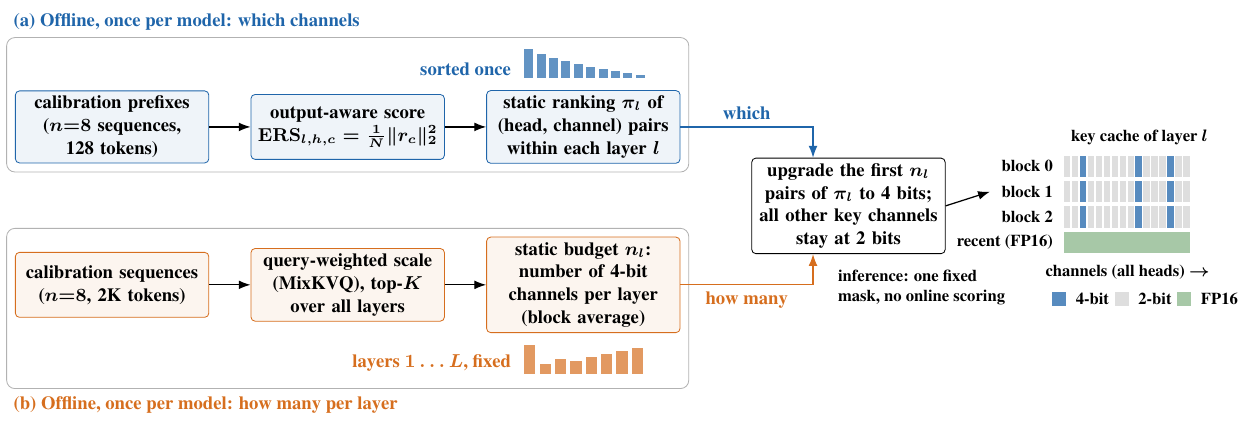}
  \caption{Overview of OARS-KV. (a) Offline, the output-aware score ERS ranks the (head, channel) pairs within each
  layer. (b) Offline, the query-weighted scale of MixKVQ sets how many 4-bit channels each layer receives. In every block, the first
  $n_l$ pairs of the ranking of layer $l$ are stored at 4 bits. At inference, OARS-KV applies this one fixed mask. Panel (a) shows eight calibration sequences, and our experiments use 32.}
  \label{fig:method}
\end{figure*}

\section{\uppercase{OARS-KV}}
\label{sec:method}
\noindent OARS-KV ranks the key channels within each layer with an output-aware score, ERS, and sets how many
channels each layer stores at 4 bits with the query-weighted scale of MixKVQ (Figure~\ref{fig:method}). Both
decisions are fixed on a few calibration sequences. Choosing channels within a layer compares
channels whose errors enter the same layer output, whereas distributing the budget compares layers whose outputs
have different scales.

\subsection{Output-Aware Channel Score}
\label{sec:ers}
\noindent Consider layer $l$ and KV head $h$ with query heads $g\in\mathcal{G}_h$. Let $A_g$ be the attention
weights computed with 2-bit keys, $V$ the FP16 values, and $W_O^{g}$ the slice of the output projection for query
head $g$. Upgrading channel $c$ from 2 to 4 bits changes the keys by $\delta k_{\cdot c}=k^{(4)}_{\cdot
c}-k^{(2)}_{\cdot c}$. The logits change by
\begin{equation}
  \Delta z^{(c)}_{g,ts}=\frac{1}{\sqrt{D}}\,q_{g,tc}\,\delta k_{sc} .
\end{equation}
This holds for post-RoPE keys. For pre-RoPE keys, we rotate $\delta k$ before the product. The attention weights change by the softmax Jacobian--vector product
\begin{equation}
  \Delta A^{(c)}_{g,t\cdot}=A_{g,t\cdot}\odot\bigl(\Delta z^{(c)}_{g,t\cdot}-\langle A_{g,t\cdot},\Delta z^{(c)}_{g,t\cdot}\rangle\bigr),
\end{equation}
and the attention-layer output changes by $r_c=\sum_{g}\Delta A^{(c)}_{g}\,V\,W_O^{g}$, which we call the output
response of channel $c$. Let $e=y-y^{(2)}$ be the output error of the layer caused by 2-bit keys, where $y$ is the FP16 output and $y^{(2)}$ the output with 2-bit keys, with FP16 values in both. Upgrading a set $S$ of
channels moves the output from $y-e$ to $y-e+r_S$, with $r_S\approx\sum_{c\in S}r_c$. Expanding the loss of the
evaluated tokens around $y$ to second order, neglecting the Hessian blocks between tokens, gives
\begin{equation}
  \Delta L_S\approx\sum_t g_t^{\top}r_{S,t}-\tfrac12\sum_t\bigl(\lVert e_t\rVert_{H_t}^2-\lVert e_t-r_{S,t}\rVert_{H_t}^2\bigr),
  \label{eq:dl}
\end{equation}
where $g_t$ and $H_t$ are the gradient and the Hessian of this loss with respect to the FP16 layer output at token
$t$, and $\lVert x\rVert_{H}^2=x^{\top}Hx$. The first term is signed and depends on the labels, that is, the true next tokens. It is unavailable at selection time. The second term rewards the reduction
of a weighted output error. Under the Gauss--Newton approximation of $H_t$ \cite{martens2020}, it does not depend on
the labels, and with $H_t\propto I$ the term in parentheses becomes proportional to
$2\langle e_t,r_{S,t}\rangle-\lVert r_{S,t}\rVert_2^2$, the reduction of the squared output error. We therefore base
the score on the second, label-independent term, and we judge the score by
perplexity, not by output error. This term follows the same second-order sensitivity principle as the criteria that prune
and quantize weights, such as Optimal Brain Surgeon \cite{obs} and GPTQ \cite{gptq}. ERS applies it to the
attention-output response of individual key-channel upgrades. Its derivation further assumes isotropic curvature
($H_t\propto I$), neglects the residual 4-bit error and drops cross-channel interactions, as we explain next. Our
contribution lies in adapting this principle to mixed-precision key-channel selection and in identifying the role of
the label-dependent first term, which no such criterion sees (Section~\ref{sec:oracle}).

\textbf{Why only the squared norm.} With $H_t\propto I$, upgrading a single channel $c$
lowers the mean squared error by $\bigl(2\langle e,r_c\rangle-\lVert r_c\rVert_2^2\bigr)/N$, where $N$ is the number
of output elements. Neglecting the residual 4-bit error, $e\approx\sum_{c'}r_{c'}$ to first order, and $\langle e,r_c\rangle$ equals $\lVert r_c\rVert_2^2$ plus the inner products $\langle r_{c'},r_c\rangle$
with the other channels. We drop these inner products as an empirical choice (Section~\ref{sec:oracle}). They are
specific to each sequence, and in our experiments their estimates from a prefix did not reliably carry over to
later tokens. We drop them mainly to
avoid overfitting the calibration prefix, and the lower cost is a secondary benefit. We do not claim that the squared
norm is better in principle than a criterion with the full Hessian. If the inner products average out, the expected reduction is $\lVert r_c\rVert_2^2/N$, and we
define the expected output-response score as
\begin{equation}
  \ers_{l,h,c}=\frac{1}{N}\lVert r_c\rVert_2^2 .
\end{equation}

\subsection{Static Ranking and Static Per-Layer Budget}
\noindent We average ERS over the 128-token prefixes of $n$ calibration sequences ($n=32$ in our experiments), once per model, to obtain a ranking
$\pi_l$ of the (head, channel) pairs of each layer. If the channels of all layers are ranked together by ERS, too many 4-bit channels go
to the last layers, because ERS grows with the layer output (Spearman rank
correlation with depth $\rho=0.76$--$0.99$). We therefore take the per-layer budget $n_l$ from a salience score whose scale is comparable across layers, by default the query-weighted scale of MixKVQ
\eqref{eq:qws} on the 128-token blocks of calibration sequences. Let $K=L\,H_{kv}\,B$ be the total
budget of channels per block, where $L$ is the number of layers and $H_{kv}$ the number of KV heads per layer. We
pool the scores of all layers and count how many of the top $K$ scores fall into each layer:
\begin{equation}
  n_{l,j}=\bigl|\{(h,d):(l,h,d)\in\operatorname{top}_K(a^{(j)})\}\bigr|.
\end{equation}
The budget $n_l$ is the mean of $n_{l,j}$ over the blocks of 8 calibration sequences of 2K tokens, rounded to
integers that sum to $K$. In every block, layer $l$ stores the first $n_l$ (head,
channel) pairs of its ranking $\pi_l$ at 4 bits.

\textbf{Per-block variant.} The online
\emph{per-block} variant recomputes $n_{l,j}$ for every block. Its per-layer budget is exactly that of MixKVQ (top-K), so comparing the two isolates the within-layer ranking.

\section{\uppercase{Evaluation}}
\label{sec:evaluation}
\noindent 
\subsection{Setup and Methodology}
\label{sec:setup}
\noindent \textbf{Models and data.} We evaluate Llama-3.2-1B-Instruct \cite{llama3}, Qwen2.5-1.5B-Instruct \cite{qwen25} and SmolLM2-1.7B-Instruct
\cite{smollm2} on C4 \cite{c4} and
WikiText-2 \cite{wikitext}. Each sample is a 128-token prefix followed by 1920 evaluated tokens, with 31 samples per
setting. For 4K, each sample has 128 + 3968 tokens, with 16 samples per setting.
A \emph{setting} is a combination of model, corpus and RoPE space (12 at 2K), and a \emph{point} is a setting at one of three budgets, $B/D=1/32$, $2/32$ or $3/32$ (36 at 2K). Samples and calibration sequences are separate, non-overlapping windows of the validation splits.

\textbf{Simulation.} We simulate quantization in one forward pass over each sample. A token sees an earlier key or value in quantized form once its block is complete and in FP16 before, so
errors propagate through the layers as in decoding.
MixKVQ (top-K) and our per-block variant share one per-layer budget from a reference pass; computing it on each
method's own cache states changes perplexity by at most 0.2\%.

\textbf{Compared methods.} All methods use the same quantizer ($G=32$, $R=128$) and the
same samples, and they store the same number of 4-bit key channels per block, except MixKVQ (threshold), whose realized channel count stays, on average, within 2.5\% of the target, at most 0.003 bits per key element.
\emph{Kitty} applies its salience score in every head and block within our quantizer.
\emph{MixKVQ} uses its published score \eqref{eq:qws}, recomputed for every block, with only its 2- and 4-bit tiers. \emph{MixKVQ (threshold)} follows the published threshold rule, restricted to the 2- and 4-bit tiers, with one model-wide threshold that we calibrate so that the
average budget equals that of OARS-KV. It is our main baseline, and all W/T/L counts are against it.
\emph{MixKVQ (top-K)} upgrades exactly the $K$ channels with the largest
scores over the model in every block.
\emph{Equal-mem.} spends the same extra bits on a larger FP16 window, with $R=128+\Delta R$ and $\Delta R=5,9,14$
tokens for the three budgets. $\Delta R$ equates the extra bits at the end of a 2K sequence, which favours the equal-memory baseline before that point.
We do not include selection metadata in the bit budget of any method. Per-block selection needs at most 0.008 bits per key element, whereas OARS-KV needs none because its mask is fixed per model.

\textbf{Metrics and statistics.} We report perplexity, and the
\emph{recovery} of a method is the share of the K2V2 loss that it recovers, (K2V2 $-$ method) / (K2V2 $-$ FP16) in
NLL. The \emph{gap to the best method} is the relative perplexity difference between a method and the best
compared method at the same point. We use paired $t$-tests on per-sample NLL, with Holm correction \cite{holm1979} within each test family at $\alpha=0.05$. We fixed the method after the 2K experiments and tested it at 4K tokens without changes.

\begin{table*}[t]
\caption{Perplexity at the largest budget (0.19 extra bits per key element). Thr.\ and Top-K are the two MixKVQ variants. The best mixed-precision result is underlined.}
\label{tab:main}
\centering
\small
\setlength{\tabcolsep}{6pt}
\begin{tabular}{lllrrrrrr}
\toprule
Model & Data & RoPE & FP16 & K2V2 & Kitty & Thr. & Top-K & Ours \\
\midrule
Llama-3.2-1B & C4 & post & 20.81 & 25.67 & 24.32 & 23.01 & 22.89 & \underline{22.73} \\
Llama-3.2-1B & C4 & pre & 20.81 & 23.31 & 22.85 & 22.24 & 22.23 & \underline{22.15} \\
Llama-3.2-1B & WT2 & post & 12.07 & 15.35 & 14.41 & 13.52 & 13.46 & \underline{13.27} \\
Llama-3.2-1B & WT2 & pre & 12.07 & 13.84 & 13.54 & 13.04 & 13.02 & \underline{12.96} \\
Qwen2.5-1.5B & C4 & post & 15.64 & 19.47 & 18.08 & 16.61 & \underline{16.58} & 16.63 \\
Qwen2.5-1.5B & C4 & pre & 15.64 & 17.53 & 16.78 & 16.40 & \underline{16.36} & 16.55 \\
Qwen2.5-1.5B & WT2 & post & 9.57 & 11.75 & 10.98 & 10.17 & \underline{10.14} & 10.21 \\
Qwen2.5-1.5B & WT2 & pre & 9.57 & 10.80 & 10.38 & 10.11 & \underline{10.09} & 10.14 \\
SmolLM2-1.7B & C4 & post & 12.87 & 14.19 & 13.63 & 13.30 & 13.29 & \underline{13.28} \\
SmolLM2-1.7B & C4 & pre & 12.87 & 13.73 & 13.45 & 13.23 & 13.22 & \underline{13.22} \\
SmolLM2-1.7B & WT2 & post & 8.31 & 9.21 & 8.80 & 8.61 & 8.59 & \underline{8.59} \\
SmolLM2-1.7B & WT2 & pre & 8.31 & 8.89 & 8.69 & 8.54 & 8.53 & \underline{8.53} \\
\bottomrule
\end{tabular}
\end{table*}

\begin{table}[t]
\caption{Perplexity gap to the best compared method at each point (\%), worst case and mean over all points (36 at 2K, 18 at 4K). W/T/L: significant wins, ties and
losses against MixKVQ (threshold), Holm-corrected.}
\label{tab:regret}
\centering
\small
\setlength{\tabcolsep}{1.1pt}
\begin{tabular}{lrrcrrc}
\toprule
 & \multicolumn{3}{c}{2K} & \multicolumn{3}{c}{4K} \\
Method & Worst & Mean & W/T/L & Worst & Mean & W/T/L \\
\midrule
Equal-mem. & 17.4 & 7.9 & 0/0/36 & -- & -- & -- \\
Kitty & 10.5 & 4.8 & 0/0/36 & 11.6 & 7.3 & 0/0/18 \\
MixKVQ, Thr. & 2.4 & 0.6 & -- & 3.0 & 0.9 & -- \\
MixKVQ, Top-K & 2.2 & 0.5 & 4/31/1 & 2.5 & 0.6 & 9/9/0 \\
Ours, per-block & 0.9 & 0.1 & 13/22/1 & 0.4 & 0.1 & 7/11/0 \\
OARS-KV & 1.1 & 0.2 & 11/24/1 & 0.6 & 0.2 & 7/11/0 \\
\bottomrule
\end{tabular}
\end{table}

\subsection{Results}
\label{sec:results}
\begin{figure}[t]
  \centering
  \includegraphics[width=\columnwidth]{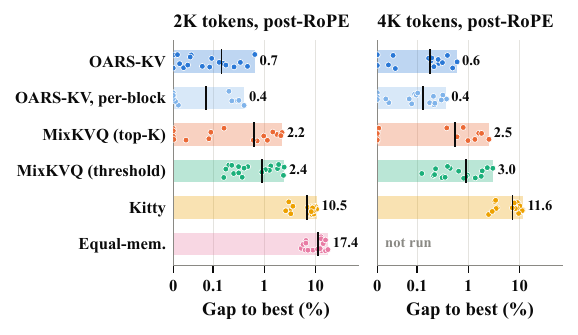}
  \caption{Perplexity gap to the best compared method (\%) of every method at each model, corpus and budget
  point with post-RoPE keys, at 2K and 4K tokens (18 points each). Bars show the worst case, dots the individual points and
  black lines the mean. The axis is linear below 0.1\% and logarithmic above. We ran the equal-memory baseline
  at 2K only.}
  \label{fig:regret}
\end{figure}

\noindent Table~\ref{tab:main} reports perplexity at the largest budget, and Table~\ref{tab:regret} and
Figure~\ref{fig:regret} summarize all budgets by the gap to the best method. OARS-KV has the lowest perplexity at
most points (23 of 36), and its worst-case gap, 1.1\%, is about half that of the best competitor, MixKVQ (2.2\%). With post-RoPE
keys, its worst-case gap (0.7\%) is less than a third of MixKVQ's (2.2\%). Against MixKVQ (threshold), OARS-KV wins 11 and loses 1 of 36 comparisons, and it loses none with post-RoPE keys. No method is best at every point. OARS-KV is best on Llama and SmolLM2, whereas on Qwen, whose first layer receives a large share of the budget, MixKVQ is slightly better, by up to 1.1\%.

At a matched bit budget, where the extra bits are spent matters most. A larger FP16 window that uses the same memory
recovers almost none of the K2V2 loss, and Kitty recovers less than half of it. The per-block variant lowers the worst case slightly, but it is statistically indistinguishable
from the fixed mask at every point, so we prefer the fixed mask, which requires no online scoring or budget allocation. Quantizing keys before RoPE reduces the K2V2 loss by 34--48\% and is compatible with every method. Combined with it, OARS-KV reaches lower perplexity than post-RoPE MixKVQ (threshold) for all six
model--corpus pairs. On Llama and Qwen, pre-RoPE quantization
also halves the loss that channel selection can still recover, so the two improvements overlap in part.

\textbf{Longer context.} We apply the ranking and the per-layer budget, calibrated on 128-token prefixes and 2K-token sequences,
unchanged to sequences of 4096 tokens (Figure~\ref{fig:regret}, Table~\ref{tab:regret}). With post-RoPE keys, the
worst-case gap of OARS-KV is 0.7\% at 2K and 0.6\% at 4K, while those of all competitors grow. Over both lengths,
OARS-KV loses none of the 36 post-RoPE comparisons against MixKVQ (threshold), whereas Kitty loses all 18
at 4K. Against MixKVQ (top-K), OARS-KV loses two comparisons, both on Qwen at the two largest budgets and by at most
0.6\%.

\textbf{Larger models.} We repeated the 2K comparison on Llama-3.1-8B-Instruct \cite{llama3} and Qwen2.5-7B-Instruct \cite{qwen25} with the same samples, quantizer and budgets (Table~\ref{tab:large}). On Qwen2.5-7B, OARS-KV has by far the smallest worst-case gap. The K2V2 loss of Llama-3.1-8B is less than half that of Llama-3.2-1B, and the good selectors lie close together, with MixKVQ (top-K) slightly ahead in the worst case. On both models, OARS-KV loses no comparison against MixKVQ (threshold), and Kitty and the equal-memory baseline remain far behind.

\begin{table}[t]
\caption{Larger models at 2K tokens: worst-case gap to the best of the six methods of Table~\ref{tab:regret} (\%, 12 points per model) and W/T/L against MixKVQ (threshold). Top-K and Thr.\ are the MixKVQ variants.}
\label{tab:large}
\centering
\small
\setlength{\tabcolsep}{2.5pt}
\begin{tabular}{lrrrc}
\toprule
Model & OARS-KV & Top-K & Thr. & W/T/L \\
\midrule
Qwen2.5-7B & 0.3 & 3.3 & 3.5 & 7/5/0 \\
Llama-3.1-8B & 0.7 & 0.6 & 0.9 & 5/7/0 \\
\bottomrule
\end{tabular}
\end{table}

\textbf{Cost.} OARS-KV computes its ranking and allocation offline. The ERS pass over the 128-token prefixes of 32
calibration sequences takes 11--27\,s on an RTX~3060 Laptop GPU.

\subsection{Analysis}
\label{sec:analysis}
\noindent Table~\ref{tab:analysis} collects the evidence behind the design choices of OARS-KV.

\begin{table}[t]
\caption{Key evidence from the analyses (2K, largest budget unless stated). Perplexity changes are relative
to the reference of each analysis. Sig.: significant, n.s.: not significant (Holm-corrected).}
\label{tab:analysis}
\centering
\small
\setlength{\tabcolsep}{2pt}
\begin{tabular}{@{}>{\raggedright\arraybackslash}p{0.30\columnwidth}>{\raggedright\arraybackslash}p{0.68\columnwidth}@{}}
\toprule
Question & Answer and evidence \\
\midrule
Does the per-layer budget matter? & Mainly on Qwen. Qwen: $-0.8$ to $-2.2$\% (4/4 sig.); Llama, SmolLM2: at most $-0.6$\% (n.s.) \\
Can the ranking be fixed offline? & Yes. No significant difference at 36/36 points; 95\% CIs within $-1.5$ and $+1.0$\% \\
Can the budget be fixed offline? & Yes. The layer explains 90--97\% of its variance. Against an equal count per layer: 16 wins, 0 losses in 36 points \\
\bottomrule
\end{tabular}
\end{table}

\textbf{Selection matters.} When every head
upgrades $B$ channels, random channels recover 8--14\% of the K2V2 loss on Llama and Qwen and the best score
35--61\%, so 64--82\% of the gain comes from \emph{which} channels are chosen. The differences between reasonable scores are an order of
magnitude smaller (0.5--1.8\% in perplexity), and they change sign between models.

\begin{figure}[t]
  \centering
  \includegraphics[width=\columnwidth]{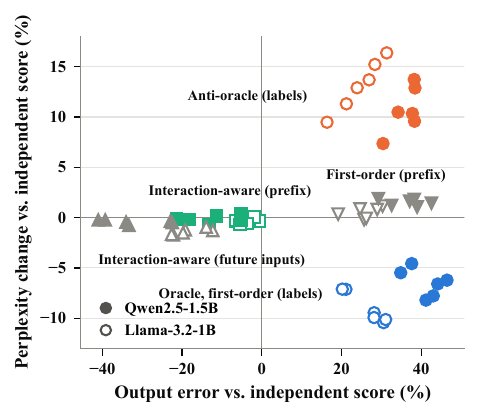}
  \caption{Similar output error, opposite perplexity change (2-bit keys, FP16 values). The origin is the independent output-error score. The axes show, relative to it, the output error on the evaluated tokens and the perplexity change in percent. The oracle selects channels by the
  first-order loss change computed with the true next tokens. The anti-oracle uses the reverse order.}
  \label{fig:oracle}
\end{figure}

\textbf{Output error is not a reliable target.}
\label{sec:oracle}
The simplest selector built on the error of the layer output upgrades the channels with the largest own
reduction of this error, $\bigl(2\langle e,r_c\rangle-\lVert r_c\rVert_2^2\bigr)/N$. This
\emph{independent output-error score} is our reference. An \emph{interaction-aware} score that also accounts for the interactions between channels lowers the output error on the evaluated tokens
by a further 4--17\% in key-only runs, but changes perplexity by at most 0.6\%. Equation~\eqref{eq:dl} explains this result, since no output-error objective sees its signed first term. We tested
its role directly with 2-bit keys and FP16 values, a 128-token prefix and 256 evaluated tokens
(Figure~\ref{fig:oracle}). A diagnostic oracle selects the channels with the largest first-order loss reduction
$-\sum_{t}g_t^{\top}r_{c,t}$ on the evaluated tokens, computed with their labels, and
an anti-oracle selects them in the reverse order. The two selections have nearly the same output error, yet the
oracle lowers perplexity and the anti-oracle raises it, on both models and both corpora. Dropping the cross terms, as ERS
does, lowers perplexity relative to the independent output-error score in 6 of 8 settings.

\textbf{Scores and levels.} Within a layer, ERS ranks channels as well as the query-weighted scale or better. Pooling over the whole
model reverses this order: the query-weighted scale improves further, whereas ERS degrades and moves the budget to the last layers. Our per-block variant is the best variant on Llama and matches the
model-wide pool on SmolLM2. On Qwen, where the first layer receives a large share of the budget, the model-wide pool
remains ahead: at the largest budget, model-wide pooling reduces the recovery of ERS from 52\% to 43\%, but increases that of the query-weighted scale from 52\% to 66\%. With the key range or the mean absolute key as the budget score, the worst-case gap stays at 1.3--1.8\%, below that of every competitor. Replacing the channel choice of these two scores with the ERS ranking
lowers perplexity in 23 of 24 comparisons, 18 of them significantly.

\textbf{Why a static allocation suffices.} Computing ERS once on a few calibration sequences instead of on the prefix of every
sequence makes no significant difference at any of the 36 points. Rankings calibrated on C4 and on WikiText-2 share 88--92\% of their top channels, and calibrating on the other corpus makes no significant difference at any of the 36 points. Eight calibration sequences retain this performance at nearly all tested
points. The per-layer budget depends almost only on the layer: the layer explains 90--97\% of the
variance of $n_{l,j}$. The budget calibrated on eight sequences is
therefore within 0.3 channels per head of the budget measured on the test sequences, and recomputing it for every
block brings no significant gain at any point.

\section{\uppercase{Related Work}}
\label{sec:related}
\noindent The KV cache can also be compressed by evicting tokens, as in H2O \cite{h2o} and StreamingLLM \cite{streamingllm}. Among quantization methods, KVQuant \cite{kvquant} quantizes keys before
the rotary embedding, and QuaRot \cite{quarot} rotates activations and the cache to
remove outliers. MiKV \cite{mikv} and ZipCache \cite{zipcache} keep important tokens at higher precision, KVTuner
\cite{kvtuner} searches layer-wise key and value precision pairs offline, and RateQuant \cite{ratequant} allocates bits across
heads. OARS-KV also fixes a layer-level budget offline, but it combines this budget with a channel-level ranking.

\section{\uppercase{Limitations}}
\noindent Our main experiments use models with 1--1.7B parameters, and we test two 7--8B models at 2K tokens only. All
models were released in 2024, and newer architectures remain to be tested. We do not measure downstream task accuracy,
and we do not compare ERS directly with criteria that use the full Hessian. Contexts go up to 4K tokens, and the 4K runs cover post-RoPE keys with 16 samples per setting. We calibrated the per-layer budget on
the same two corpora that we evaluate, and we did not test code, mathematics or other languages. We simulate quantization, so we report no kernel throughput and did not measure the decoding cost of pre-RoPE storage. Only keys use mixed precision, and values stay at 2 bits. Our largest budget, 3/32 of the key channels
(9.4\%), is below the default fraction of Kitty (12.5\%).

\section{\uppercase{Conclusions}}
\label{sec:conclusion}
\noindent The choice of channels accounts for most of the gain of channel-wise mixed precision for 2-bit KV caches,
and a lower local output error does not ensure a lower perplexity. OARS-KV therefore ranks the channels within a layer
with ERS and takes the per-layer budget from the query-weighted scale. In the main 1--1.7B benchmark, its worst-case
gap to the best method is about half that of the strongest competitor.

In practice, OARS-KV needs only a short offline calibration. Its single fixed mask requires no online scoring or per-block selection metadata, which allows a fixed channel layout in each layer.

Four threads of future work follow from our limitations. First, a kernel implementation would measure throughput and
the decoding cost of pre-RoPE storage. Second, long-context and downstream benchmarks would test whether the
perplexity gains carry over to tasks. Third, ERS could also select value channels and could be compared with criteria
that use the full Hessian. Fourth, newer model families would show how far the static mask generalizes.

\section*{\uppercase{Acknowledgements}}
\begin{itemize}
  \setlength{\itemsep}{0pt}
  \item \textbf{Financial and other Support:} Computing resources used in this work were provided by the National
  Center for High Performance Computing of Turkey (UHeM) under grant number 4029532026.
  \item \textbf{Conflicts of Interest:} The authors have no conflicts of interest to declare.
  \item \textbf{AI Tools:} We used Claude \cite{claude} in all sections to draft and edit the text, to search the
  literature, and to implement the experiment and plotting scripts and the TikZ source of Figure~\ref{fig:method}. We
  directed the study, revised all of the text and checked every cited work against its original source. We ran all
  experiments ourselves, generated all figures from the recorded results, checked all reported numbers against them
  and take full responsibility for the content.
\end{itemize}

\bibliographystyle{apalike}
{\small
\bibliography{references}}

\end{document}